# GPCRproc: Predicting ligand-dependent activation transition-state structures of G-Protein-Coupled-Receptors

Jianyu Yang[1,†], Yuzhe Zhou[1,3,†], Rujuan Ti[3], Kun Xi[3], Chuhao Wu[3], Zhen Li[4], Hao Wu[2,*], Lizhe Zhu[1,3,*]

[1] Warshel Institute for Computational Biology, Department of Bioinformatics, School of Medicine, The Chinese University of Hong Kong, Shenzhen 518172, China.

[2] School of Mathematical Sciences, Institute of Natural Sciences and MOE-LSC, Shanghai Jiao Tong University, Shanghai 200240, China.

[3] Ridging Biotechnology Co. Ltd., Unit B, 9th Floor, Building 1, Weiguang Life Science Park Phase II, Beizhen Road 669, Guangming District, Shenzhen, China.

[4] School of Science and Engineering, The Chinese University of Hong Kong, Shenzhen 518172, China.

† These authors contributed equally.

* Corresponding authors: Hao Wu (hwu81@sjtu.edu.cn); Lizhe Zhu (zhulizhe@cuhk.edu.cn).

## Introduction

Biomolecular interactions are dynamic processes that unfold through molecular encounters, association, conformational rearrangements, and dissociation. However, current approaches to characterizing biomolecular interactions largely adopt an occupancy-driven, thermodynamic framework, focusing on whether two molecules interact, the structure and stability of their complex, and fractional occupancy at equilibrium. To capture conformational dynamics beyond this static picture, ensemble-based approaches seek to identify the accessible stable conformational states and their equilibrium populations.[1] Yet even complete knowledge of these states and their populations does not specify how rapidly the system moves between them. Transition rates among stable states are therefore crucial for understanding biomolecular interactions. For example, association and dissociation rate constants (k_on and k_off) determine how rapidly ligand–target binding is established and lost, with slow dissociation extending inhibitor residence times.[2][3] Kinetics also shapes signal transduction and amplification: in G protein-coupled receptors (GPCRs), receptor activation and downstream G-protein responses develop on distinct timescales, producing time-dependent changes in signaling efficacy, potency, and amplification.[4]

Within transition-state theory, transition rates are determined by the free-energy cost of reaching a transition state from the initial state.[5] Transition-state structures reveal the atomic arrangements through which interactions are reorganized, helping identify contacts and conformational changes associated with the transition mechanism.[6] This information can guide molecular modifications intended to alter binding or activation pathways and support the design of inhibitors, agonists, and allosteric modulators. For example, transition-state analysis of sphingosine-1-phosphate receptors has identified residues involved in agonist subtype selectivity and informed selective ligand design.[7] Applying such insights to the design of new ligands requires access to their corresponding transition-state structures. This need motivates biomolecular AI models that predict ligand-dependent transition-state structures, providing a structural basis for prospective molecular design and the investigation of interaction kinetics.

A major obstacle to transition-state structure prediction is the limited availability of transition-state data for model training.[8] Transition-state configurations are short-lived and sparsely populated, making them difficult to capture directly through conventional structural experiments.[7] Molecular dynamics (MD) simulations can access these configurations, but conventional trajectories spend much of their time within stable basins, waiting for rare transitions. Obtaining sufficient transition-region samples across diverse molecular systems therefore requires substantial computational effort, limiting the supply of transition-state structures for learning.[1][8]

Recent AI models offer complementary capabilities for biomolecular structure prediction and conformational sampling. AlphaFold 3 predicts biomolecular complex structures, while DiffDock predicts ligand binding poses relative to an input receptor structure.[9][10] BioEmu learns protein equilibrium ensembles from predicted structures and MD trajectories, with thermodynamic calibration informed by experimental protein stability measurements.[1] BioEmu2 further supports ligand-containing complexes and time propagation.[11] Targeted guidance of BioEmu has also increased sampling of low-probability transition-region configurations in a model protein system.[12] Together, these methods provide structural and conformational priors for transition-state modeling. However, direct prediction of the activation transition-state structure of a receptor–ligand complex for a given ligand remains insufficiently addressed.

Travelling-salesman-based automated path searching (TAPS), combined with free-energy profiling, provides a systematic route to obtaining transition-state reference structures along ligand-dependent receptor activation pathways.[7] Here, we develop GPCRproc by combining structural priors from pretrained BioEmu and DiffDock-Pocket components with a small TAPS-derived dataset comprising 220 TS reference structures from 22 S1PR1 ligand systems.[1][13] The model predicts activation transition-state structures for a given ligand using TS-supervised backbone selection and all-atom complex ranking. The backbone selector is ligand-conditioned, and DiffDock-Pocket reconstructs candidate complexes in reference-defined pockets between the two selection steps. GPCRs, a major family of therapeutic targets, provide a relevant setting for evaluating this strategy.[14][15] Transition-state structures of GPCR–ligand complexes can inform both antagonist and agonist design by revealing the ligand–receptor contacts and conformational rearrangements involved in binding, dissociation, or receptor activation.[2][7] Established TAPS workflows also enable the systematic generation of GPCR activation pathways and associated transition-state reference structures for task-specific model development.[7] In this paper, we focus on S1PR1, for which experimental inactive and active structures and ligand-dependent activation pathways are available.[7][16][17] Our prediction target is the kinetic bottleneck conformation along the minimum free energy path (MFEP) connecting the inactive and active states of ligand-bound S1PR1, with transition-state identity assessed by committor analysis.[6]

# Methods

## Overview of the GPCRproc framework

We developed GPCRproc to reconstruct ligand-associated transition-state (TS) complexes of sphingosine-1-phosphate receptor 1 (S1PR1) from a receptor conformational ensemble. The framework comprises three sequential modules: selection of receptor backbones, ligand-conditioned all-atom reconstruction and structural quality estimation of the resulting protein–ligand complexes. The modules were developed and applied separately. The ligand-conditioned first module uses ligand information to score receptor conformations. The reconstruction and quality-estimation modules also incorporate ligand chemistry.

Let $\mathrm{B}$ denote the candidate-ranking backbone ensemble and $L$ the ligand chemical structure. The reconstruction context is $\mathrm{I}_s=(\Omega_s,R_s^{\mathrm{input}})$, where $\Omega_s$ denotes pocket information and $R_s^{\mathrm{input}}$ is the per-system structural context used during reconstruction. A ligand-conditioned backbone-scoring function $f_\phi$ selects the highest-scoring subset $\mathrm{B}_K$. All-atom reconstruction produces a ligand-specific candidate pool $\mathrm{P}(L;\mathrm{B}_K,\mathrm{I}_s)$. A learned quality estimator $\hat{d}_\theta$ then ranks these candidates using a structural quality score informed by their predicted deviations from a ligand-associated TS reference.

## Training references and structural labels

A receptor conformational ensemble was generated with BioEmu.[1] For each training system, TS-associated receptor conformations supplied the backbone-selection references. For full-complex supervision, a prespecified rank-1 complex from the enhanced-sampling TS reference ensemble defined the unique full-atom reference $G_s$ for each system $s$. Here, rank refers to the prespecified enhanced-sampling reference ensemble. Other sampled conformations received continuous structural-error labels relative to $G_s$.

## Leave-one-ligand-out evaluation

Generalization across ligand systems was assessed by 22-fold leave-one-ligand-out (LOLO) evaluation. In each fold, one ligand system was held out for testing and the remaining 21 systems were used for training. Each of the 22 systems served once as the test system. Evaluation metrics were summarized as unweighted macro-averages across the 22 folds, giving equal weight to each ligand system.

## Backbone representation

Backbones were represented by a combination of collective-coordinate and helix-level geometric features. Let $\mathrm{u}_i=\mathrm{vec}(\tilde{\mathrm{X}}_i)\in \mathrm{R}^{600}$ be the flattened, aligned coordinates of the 200 TM C$\alpha$ atoms in backbone $i$. Coordinate-wise standardization and principal component analysis (PCA) were fitted using only the selector-fitting structures. The first 64 principal components were retained:

$$\tilde{\mathrm{u}}_i=\mathrm{D}_u^{-1}(\mathrm{u}_i-\mathrm{\mu}_u), \qquad \mathrm{z}_i=\mathrm{W}_{64}^{\mathrm{T}}(\tilde{\mathrm{u}}_i-\overline{\tilde{\mathrm{u}}}), \tag{1}$$

where $\mathrm{\mu}_u$ and $\mathrm{D}_u$ contain the training-set coordinate means and standard deviations, respectively; $\overline{\tilde{\mathrm{u}}}$ is the PCA centring vector; and $\mathrm{W}_{64}\in \mathrm{R}^{600\times 64}$ contains the retained loading vectors. The fitted transformations were applied unchanged to the ranking pool.

For helix $h$, containing $n_h$ C$\alpha$ coordinates $\{\mathrm{x}_{ha}\}_{a=1}^{n_h}$, we calculated its centre $\mathrm{c}_h$, end-to-end length $\ell_h$ and unit axis $\mathrm{a}_h$:

$$\mathrm{c}_h=\frac{1}{n_h}\sum_{a=1}^{n_h}\mathrm{x}_{ha}, \qquad \ell_h=\|\mathrm{x}_{hn_h}-\mathrm{x}_{h1}\|_2, \qquad \mathrm{a}_h=\frac{\mathrm{x}_{hn_h}-\mathrm{x}_{h1}}{\max(\ell_h,10^{-8}\ \text{Å})}. \tag{2}$$

The radial dispersion about this axis was

$$r_h=\left[\frac{1}{n_h}\sum_{a=1}^{n_h}\left\|(\mathrm{I}-\mathrm{a}_h\mathrm{a}_h^{\mathrm{T}})(\mathrm{x}_{ha}-\mathrm{c}_h)\right\|_2^2\right]^{1/2}. \tag{3}$$

The geometry vector concatenated the seven centres relative to $\overline{\mathrm{c}}=7^{-1}\sum_h \mathrm{c}_h$, the seven lengths, the seven radial dispersions, the 21 pairwise centre distances and the 21 absolute helix-axis cosine similarities:

$$\mathrm{g}_i=\left[\{\mathrm{c}_h-\overline{\mathrm{c}}\}_{h=1}^{7}, \{\ell_h\}_{h=1}^{7}, \{r_h\}_{h=1}^{7}, \{\|\mathrm{c}_h-\mathrm{c}_k\|_2\}_{h<k}, \{|\mathrm{a}_h^{\mathrm{T}}\mathrm{a}_k|\}_{h<k}\right]\in \mathrm{R}^{77}. \tag{4}$$

After training-set standardization of $\mathrm{g}_i$, the backbone feature vector was $\mathrm{v}_i=[\mathrm{z}_i;\tilde{\mathrm{g}}_i]\in \mathrm{R}^{141}$. Absolute axis similarities made this feature insensitive to axis sign; all coordinate-dependent features were interpreted in the aligned receptor frame.

## Backbone scoring and selection

For backbone $B_i$ and training system $s$, let $\mathrm{T}_s$ be the set of available TS-associated backbone references. Let $d_{\mathrm{BB}}(B_i,T)$ denote the precomputed backbone deviation between candidate $B_i$ and reference $T$. The system-specific distance was the minimum deviation over that system's TS references. Coordinates were superposed by the Kabsch algorithm[18] using the 83-C$\alpha$ TM2–TM4 set. The system-specific backbone deviation was defined as follows:

$$\begin{gathered} d_{\mathrm{BB}}(B_i,T)=\left[\frac{1}{117}\sum_{a\in \mathrm{E}}\left\|\mathrm{R}^{*}\mathrm{x}_{ia}+\mathrm{t}^{*}-\mathrm{y}_{Ta}\right\|_2^2\right]^{1/2}, \\ d_{is}=\min_{T\in \mathrm{T}_s} d_{\mathrm{BB}}(B_i,T). \end{gathered} \tag{5}$$

where $\mathrm{E}$ is the 117-C$\alpha$ TM1/TM5/TM6/TM7 evaluation set and $(\mathrm{R}^*, \mathrm{t}^*)$ is obtained once from the 83-C$\alpha$ TM2–TM4 alignment set, without refitting on $\mathrm{E}$.

The ligand-conditioned selector ranked the 2,432 test backbones separately for each ligand using ligand information and transmembrane-helix geometry. The five highest-ranked backbones for each ligand were carried forward to reconstruction.

## Pocket-conditioned complex reconstruction

Selected C$\alpha$ conformations were converted to full backbone structures with PULCHRA,[19] and initial side chains were reconstructed with H-Packer.[20] Each receptor was paired with the ligand chemical structure under a reference-defined known-pocket protocol. Let $R_s^{\mathrm{ref}}$ denote the prespecified reference complex used to define this condition for system $s$. The pocket centre was the reference ligand centroid after the receptor in $R_s^{\mathrm{ref}}$ had been aligned to the reconstructed receptor using the TM2–TM4 C$\alpha$ set. The flexible-residue mask was derived from the same complex. External reference complexes supplied these known-pocket conditioning variables and the coordinates used for evaluation; candidate ligand coordinates were generated by the docking sampler.

Flexible side chains comprised residues with a side-chain heavy atom within 5 Å of the reference ligand, supplemented by a fixed 15-residue panel (Supplementary Table S1). DiffDock-Pocket[13] was used with pretrained score and confidence models to sample ligand translation, orientation and internal torsions together with the permitted receptor side-chain torsions.

The conditional generation step can be represented as

$$C_{ij} = \mathrm{D}_\psi \left( \mathrm{R}(B_i), L, \mathrm{I}_s; \xi_{ij} \right), \qquad \mathrm{P}(L) = \{C_{ij}\}_{i,j}, \tag{6}$$

where $\mathrm{R}$ denotes backbone reconstruction and initial side-chain packing, $\mathrm{D}_\psi$ is the pretrained docking sampler, $j$ indexes generated candidates and $\xi_{ij}$ represents sampling randomness.

## Full-complex quality estimation

The third stage evaluated each reconstructed receptor–ligand complex. Inputs comprised heavy-atom coordinates, atomic numbers, atom-role labels, residue membership and intraligand bond connectivity. Atom-role labels distinguished the protein backbone, protein side chains and ligand. The model used bond endpoint indices, and residue indices encoded atom membership. Amino-acid identity, bond order and aromaticity were not encoded as input features.

The ranker used separate element embeddings for protein and ligand atoms and an embedding of atom roles. Three branches encoded protein–ligand contacts, ligand-bond geometry and residue-level protein geometry. The contact branch combined the element and role embeddings of each ligand atom and its local receptor neighbours with a radial-basis representation of their distance, then applied an MLP followed by mean and maximum pooling. The ligand branch encoded bond endpoints and bond-length radial features and averaged the resulting bond representations. The residue branch combined residue-pooled atom embeddings with radial features describing intra-residue spread and distances from each residue centre to the protein and ligand centres. Mean and uncentred second-moment pooling produced protein-level summaries; the same two statistics were calculated over ligand element embeddings.

The pooled contact, bond, residue and ligand summaries were concatenated and projected through a shared MLP to obtain $\mathrm{h}_\theta(C) \in \mathrm{R}^{64}$.

The model used four separate regression heads for the full-complex, backbone, side-chain and ligand errors. Each head applied a linear projection from the shared representation to a scalar followed by a softplus activation:

$$\begin{gathered} \hat{d}_t(C)=\text{softplus}\left(\mathrm{w}_t^{\mathrm{T}}\mathrm{h}_\theta(C)+b_t\right), \\ t\in\{\text{complex,backbone,sidechain,ligand}\}. \end{gathered} \tag{7}$$

Here $\text{softplus}(x)=\log(1+e^x)$. Thus, all four outputs were continuous non-negative structural-error estimates.

The four regression heads were trained jointly with equally weighted, standardized Smooth L1 losses. Residue-specific ligand contact features from the fixed 15-residue pocket were combined with the shared representation. The ranking score incorporated the predicted complex error, a ligand-error prediction and a learned pose correction. Pose-related regression and orientation-ranking losses were included during training. The resulting score was used to rank generated candidates; the estimator did not modify their coordinates. Structural matching, loss construction, training settings and candidate-generation parameters are described in the Supplementary Methods.

# Results

We evaluated the workflow in two experiments. In the 22-system leave-one-ligand-out experiment (22-LOLO), each of the 22 original ligand systems was held out in turn, and the remaining 21 systems were used for training in that fold. In the independent external experiment (New11), fixed models were evaluated on 11 additional ligand systems for backbone selection. Ten of those systems had complete candidate pools for the all-atom comparison.

## BioEmu generates S1PR1 backbones that match TS references

We used BioEmu, a foundation model for sampling protein equilibrium ensembles, to generate candidate receptor backbones for the S1PR1 transition state (TS). Its output comprised receptor backbone conformations without side-chain or ligand coordinates. Of 5,000 generated samples, 4,865 passed BioEmu’s structural **quality-control (QC)** checks. BioEmu supplied this ensemble without assigning a TS score to individual backbones.

To assess whether 5,000 BioEmu samples provided an adequate candidate pool for TS-directed backbone selection, we examined reference coverage as a function of sample size at a backbone root-mean-square deviation (RMSD) cutoff of 2.0 Å (Fig. 1a). As the number of generated samples increased from 1,000 to 2,000, the number of backbones passing quality control rose from 967 to 1,942, and coverage of the training TS reference set increased from 87.7% to 93.2%. At 5,000 samples, 207 of the 220 training TS reference backbones were covered (94.1%), an increase of 0.9 percentage points from the 2,000-sample checkpoint. At this 5,000-sample endpoint, all 11 New11 TS reference backbones were also covered. To assess the availability of TS-like candidates within the final ensemble, we compared its 4,865 QC-passing backbones with both reference sets. Of these, 4,566 matched at least one training TS reference, and 2,647 matched at least one New11 TS reference, corresponding to 93.9% and 54.4%, respectively (Fig. 1b). **The high reference coverage and availability of TS-like candidates support using the 5,000-sample ensemble for subsequent backbone selection.**

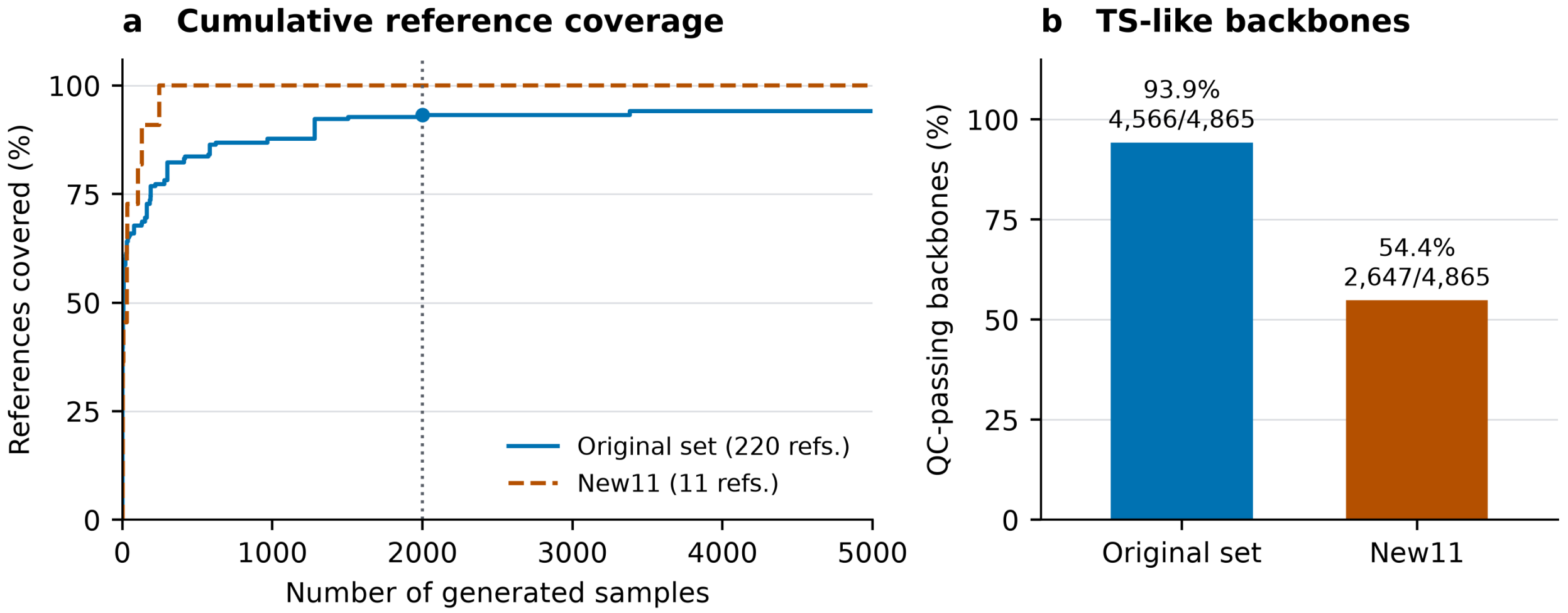

**Figure 1 | Coverage of TS reference backbones and TS-like conformations in the BioEmu ensemble. a, Cumulative fraction of TS reference backbones matched by at least one BioEmu backbone passing quality control (QC) as the number of generated samples increased. The training TS reference set, labelled “Original set,” contained 220 TS backbones (blue solid line), and New11 contained 11 TS backbones (orange dashed line). The vertical dotted line marks 2,000 generated samples. b, Fraction of the 4,865 QC-passing backbones obtained from 5,000 generated samples that matched at least one TS reference in each set. Matches were found for 4,566 backbones against the training TS reference set (93.9%) and 2,647 backbones against New11 (54.4%). A match was defined by a backbone RMSD within 2.0 Å, calculated over the Cα atoms of TM1 and TM5–TM7 after structural alignment using the Cα atoms of TM2–TM4.**

## Selection of TS-like BioEmu backbones using references from 22 ligand systems

To identify ligand-associated TS-like backbones within the BioEmu ensemble, we trained a ligand-conditioned backbone selector (classifier 1) using TS reference backbones from a set of 22 S1PR1 ligand systems. For each ligand, the classifier used ligand information and transmembrane helix geometry to rank the 2,432 test backbones held out from the 4,865 QC-passing BioEmu backbones. **The five highest-ranked backbones for each ligand were then carried forward for side-chain reconstruction and docking to generate candidate ligand–receptor complexes.**

**We evaluated backbone-selection performance in the 22-LOLO and New11 experiments. RMSD was calculated over the Cα atoms of TM1 and TM5–TM7 after alignment using the Cα atoms of TM2–TM4.** At a 2.0 Å RMSD cutoff, the test pool contained a matching backbone for all 22 systems in 22-LOLO and all 11 systems in New11. The top-five shortlist retained a match for 63.6% of the 22-LOLO systems (14/22) and 72.7% of the New11 systems (8/11). Extending the shortlist to ten backbones retained matches in the same systems in both experiments (Fig. 2a).

We next assessed how closely the selected backbones matched the TS references. Across ligand systems, the Top-1 RMSD averaged 1.878 Å in 22-LOLO and 2.006 Å in New11. Best@5 averaged 1.756 and **1.895** Å, respectively, compared with **mean ranked-pool Oracle RMSDs** of 1.517 and 1.663 Å. **Extending the shortlist to ten backbones gave mean Best@10 values of 1.724 and 1.886 Å, reductions of 0.032 and 0.009 Å relative to Best@5, respectively (Fig. 2b).** The mean Best@5–Oracle gaps of 0.239 and **0.232 Å**, together with the limited gain from retaining ten candidates, support using five backbones per ligand for subsequent reconstruction.

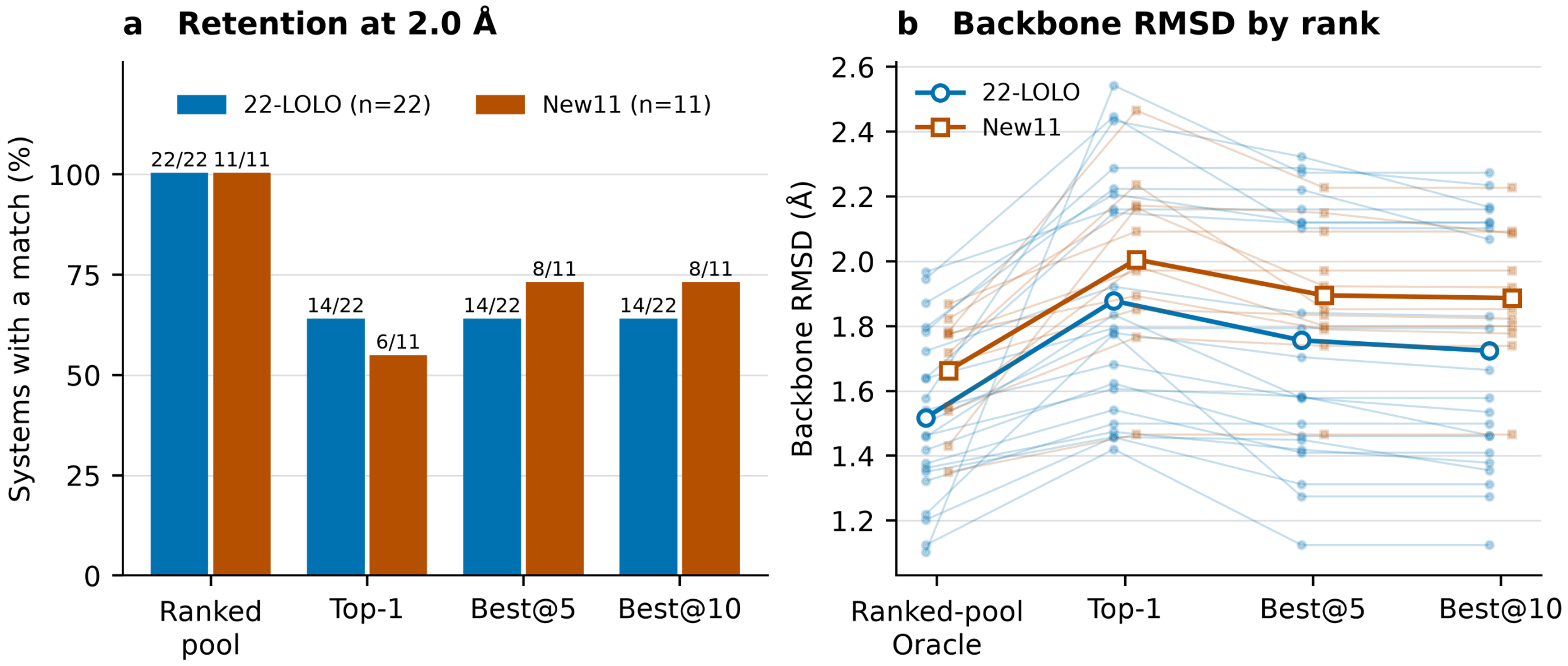

**Figure 2 | Ligand-conditioned selection of TS-like BioEmu backbones. a, Percentage of ligand systems with at least one backbone within 2.0 Å RMSD of a TS reference in the ranked test pool or among the highest-ranked candidates. Results are shown for 22-LOLO (22 systems, blue) and New11 (11 systems, orange). Labels above the bars indicate the number of systems with a match and the total number evaluated. b, Backbone RMSD for the ranked-pool Oracle, Top-1, Best@5 and Best@10. For each ligand system, Top-1 denotes the first-ranked backbone, and Best@5 and Best@10 denote the lowest RMSD among the five and ten highest-ranked backbones, respectively. The ranked-pool Oracle denotes the lowest RMSD among all 2,432 test backbones. Thin lines connect results for individual ligand systems, and thick lines with larger markers show means across systems. Each backbone was compared with the nearest TS reference for its ligand system. RMSD was calculated over the Cα atoms of TM1 and TM5–TM7 after alignment using the Cα atoms of TM2–TM4.**

## Generation and ranking of ligand-specific binding interfaces with DiffDock-Pocket

We reconstructed backbone atoms on the five highest-ranked Cα traces per ligand with PULCHRA and added initial receptor side chains with H-Packer. For each ligand, the reference complex defined the pocket centre and the set of flexible residues. Starting from the ligand chemical structure, DiffDock-Pocket (DDP) sampled its position, orientation and internal torsions together with the torsions of flexible pocket side chains. DDP generated 50 poses per backbone, for 250 candidate complexes per ligand system. **Complete candidate pools were available for all 22 systems in 22-LOLO and ten systems in New11. The remaining New11 system, z33, was excluded from the all-atom evaluation because its two backbone docking runs were incomplete.**

We first assessed the closest structural matches to the TS references available in the generated pools. For each ligand system, the candidate with the lowest complex RMSD to its prespecified TS reference defined the pool Oracle. Across ligand systems, the Oracle RMSD averaged 3.875 Å in 22-LOLO and 3.979 Å in New11. In these same Oracle structures, the mean ligand RMSDs were 2.618 and 2.893 Å, and the mean 4 Å pocket side-chain RMSDs were 2.259 and 2.040 Å, respectively (Fig. 3a).

We next assessed how closely the complexes selected by DDP’s confidence model matched the TS reference structures. The mean complex RMSDs of DDP Top-1 and Best@5 were 4.022 and 3.916 Å in 22-LOLO, and 4.174 and 4.121 Å in New11 (Fig. 3b). The mean Top-1–Oracle gaps were 0.147 Å in 22-LOLO and 0.194 Å in New11. Retaining five candidates narrowed these gaps to 0.041 and 0.142 Å, respectively. Thus, DDP’s top-five shortlists contained closer matches to the TS references on average than its first-ranked candidates.

DDP’s confidence model was trained to assess recovery of experimentally determined stable bound complexes from PDBbind 2020. Its positive training label required ligand RMSD within 2 Å and flexible side-chain RMSD within 1 Å of the reference complex (Plainer et al., Section 3.4). Because S1PR1 is a membrane GPCR, we also considered DDP’s original nine-target membrane-protein benchmark, in which it achieved a Top-1 docking success rate of 33.3% using crystal receptor inputs and a 2 Å ligand RMSD threshold (Plainer et al., Supplement F.3, Table 15). For our task, ranking should reflect the similarity of the complete complex to a ligand-associated TS reference. We therefore trained an all-atom quality estimator (classifier 2) using TS reference complexes to score the generated candidates.

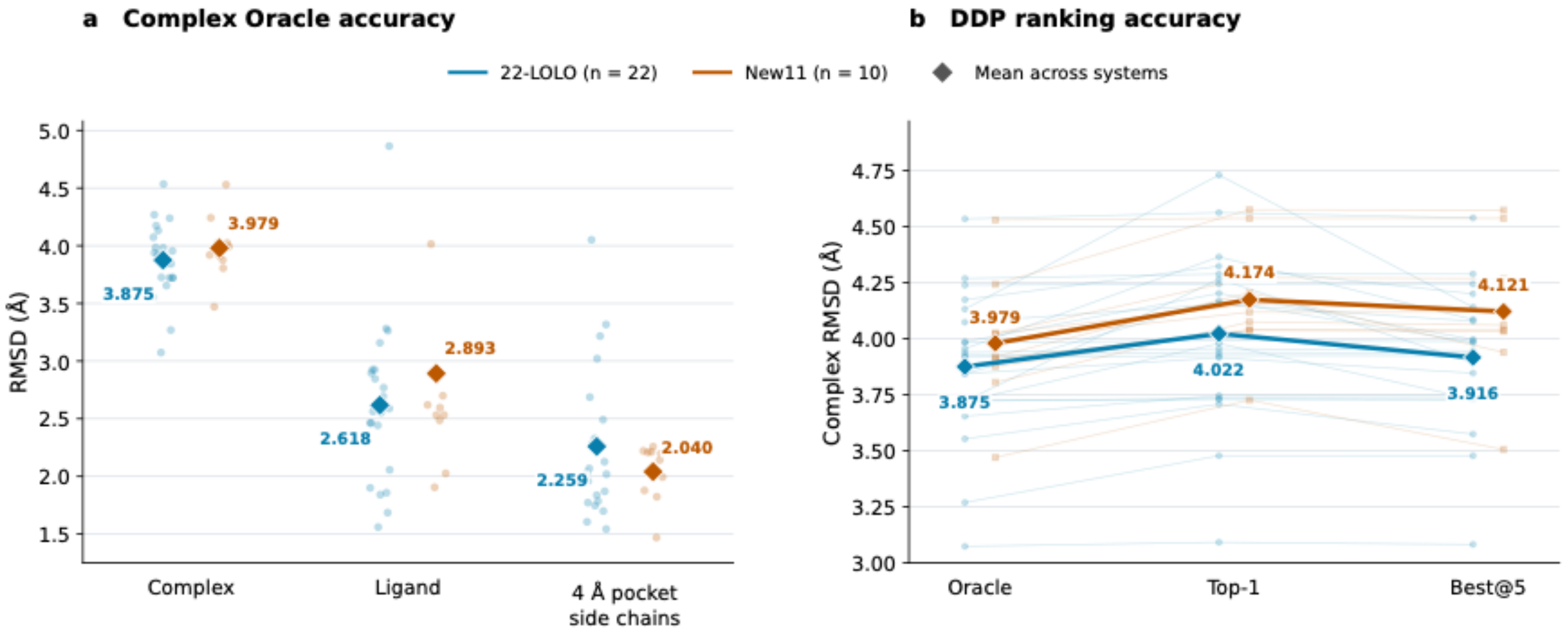

**Figure 3 | Accuracy of DDP-generated complexes and confidence-based selection. Results are shown for 22-LOLO (22 systems, blue) and New11 (ten systems, orange). a, Complex, ligand and 4 Å pocket side-chain RMSDs of the complex Oracle. For each ligand system, the Oracle was selected by the lowest complex heavy-atom RMSD among all 250 generated candidates. Ligand and pocket RMSDs were measured on that same structure. Small points represent individual systems, and diamonds indicate means across systems. b, Complex RMSD of the Oracle, DDP Top-1 and DDP Best@5. Top-1 denotes the candidate with the highest DDP confidence. Best@5 denotes the candidate with the lowest complex RMSD among the five highest-confidence candidates. Small points in a and thin lines in b represent individual ligand systems. Large diamonds indicate means across systems, with equal weight given to each system. Numerical labels report these means. The 4 Å pocket comprises residues with a side-chain heavy atom within 4 Å of a ligand heavy atom in the TS reference, and pocket RMSD was calculated over matched side-chain heavy atoms. Complex RMSD was calculated over the 2,423 matched protein heavy atoms and all ligand heavy atoms. All RMSDs were measured relative to the prespecified TS reference.**

## Selection of TS-like all-atom complexes using references from 22 ligand systems

To select TS-like ligand poses and side-chain conformations, we trained the GPCRproc all-atom quality estimator (classifier 2) on TS reference complexes from the same 22 S1PR1 ligand systems. Each training conformation was labelled by its deviation from its system’s TS reference. For each test ligand, we ranked the same pool of 250 DDP-generated candidates using classifier 2 and DDP confidence, and compared their selected structures using complex, ligand and pocket side-chain RMSDs.

In 22-LOLO, the mean Top-1 complex RMSDs for classifier 2 and DDP were 4.083 and 4.022 Å, respectively. Their mean Best@5 complex RMSDs were 3.985 and 3.916 Å. Across the ten New11 systems, the corresponding Top-1 means were 4.184 and 4.174 Å, and the Best@5 means were 4.028 and 4.121 Å. The shared complex Oracle averaged 3.875 Å in 22-LOLO and 3.979 Å in New11 (Fig. 4a,b). Per-system complex RMSDs and gaps to the Oracle are provided in Fig. S2.

We next examined ligand placement in these same selected structures. In 22-LOLO, the mean ligand RMSDs for classifier 2 and DDP were 4.754 and 4.974 Å for Top-1, and 3.712 and 3.497 Å for Best@5, respectively. In New11, the corresponding means were 5.481 and 3.370 Å for Top-1, and 3.696 and 3.112 Å for Best@5 (Fig. 4a,b).

Interface side-chain accuracy was evaluated using the Fixed-15 and 4 Å pocket residue sets. For Fixed-15 side chains, the mean RMSDs for classifier 2 and DDP in 22-LOLO were 2.914 and 2.970 Å for Top-1, and 2.818 and 2.859 Å for Best@5, respectively. In New11, the corresponding means were 2.856 and 2.854 Å for Top-1, and 2.773 and 2.936 Å for Best@5.

For the 4 Å pocket side chains, the mean RMSDs for classifier 2 and DDP in 22-LOLO were 2.373 and 2.362 Å for Top-1, and 2.331 and 2.313 Å for Best@5, respectively. In New11, the corresponding means were 2.145 and 2.220 Å for Top-1, and 2.116 and 2.241 Å for Best@5 (Fig. 4a,b).

We further examined ligand-pose and pocket side-chain accuracy in the two positive ligand systems in the New11 test set. For ponesimod (Fig. 4c), the classifier 2 and DDP first choices had ligand RMSDs of 2.667 and 4.216 Å, respectively, and similar pocket RMSDs of 2.153 and 2.158 Å. For new3_rdg001, classifier 2 ranked a pose with a ligand RMSD of 12.300 Å first, compared with 2.849 Å for DDP. The classifier 2 Best@5 candidate had a ligand RMSD of 2.378 Å and a 4 Å pocket RMSD of 2.923 Å, compared with a pocket RMSD of 2.656 Å for its Top-1 candidate (Fig. 4d). Individual local RMSDs for both systems are reported in Fig. S1.

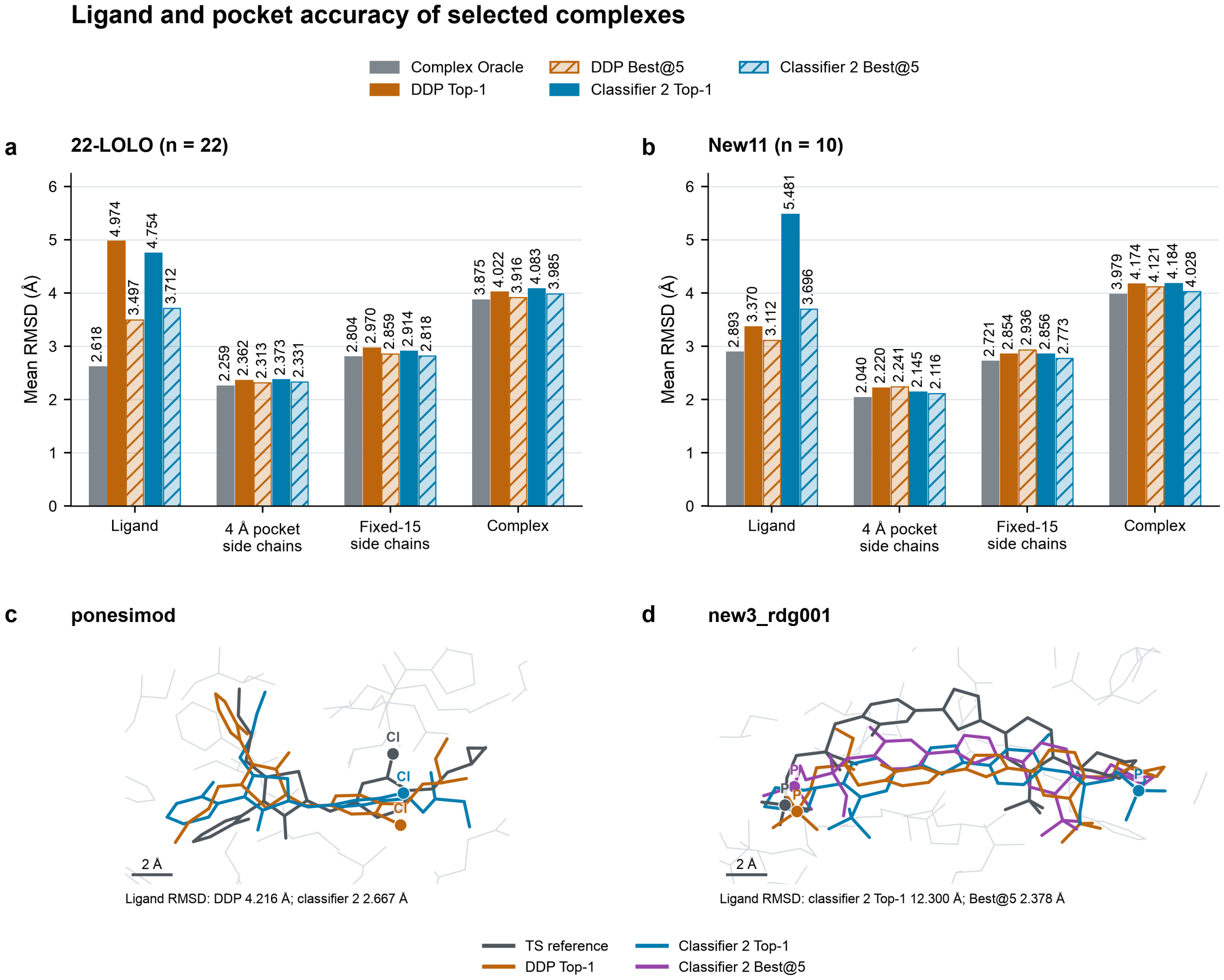

**Figure 4 | Ligand and pocket accuracy of complexes selected by classifier 2 and DDP. a,b, Mean ligand, 4 Å pocket side-chain, Fixed-15 side-chain and complex heavy-atom RMSDs in 22-LOLO (22 systems, a) and New11 (ten systems, b). Each mean gives equal weight to each ligand system. Solid bars indicate Top-1 and hatched bars indicate Best@5. Top-1 is the first-ranked candidate under each ranking. Best@5 is the candidate with the lowest reference complex RMSD among each ranker’s first five, and the complex Oracle is the candidate with the lowest complex RMSD among all 250 candidates. All four RMSDs are measured on that same selected structure. The local RMSDs of the complex Oracle are therefore not independently minimized over the pool. c,d, Ligand-pose overlays for ponesimod (c) and new3_rdg001 (d). The TS reference is dark grey, DDP Top-1 is orange, classifier 2 Top-1 is blue, and classifier 2 Best@5 is purple. Pale grey lines show reference pocket residues. The labelled chlorine atom in ponesimod and phosphorus atom in new3_rdg001 mark corresponding atoms. Structures retain the receptor alignment on the 83 Cα atoms of TM2–TM4, without an additional ligand fit. Fixed-15 RMSD uses matched side-chain heavy atoms in the prespecified set of 15 residues. The 4 Å pocket comprises residues with a side-chain heavy atom within 4 Å of a ligand heavy atom in the TS reference, and its RMSD uses matched side-chain heavy atoms. All RMSDs are relative to the prespecified TS reference. Numerical labels in a,b report means. Scale bars, 2 Å.**

# Discussion

Obtaining the transition state for the conformational changes of large biomolecules or molecular complexes through molecular dynamics simulations has been a daunting challenges for decades. The obstacle originates from the high dimensionality of the space in which the molecular motions of bio-macromolecules is defined. The numerous atoms involved in the conformational changes not only cause the expensive force calculations, some prior knowledge of key atoms for characterizing the transition state is at the same time the pre-condition to assist the molecular system in escaping stable states and therefore accelerating the simulations without losing the information about the transition state. This self-contradicting cycle, known as the reaction coordinate problem in theoretical chemistry, has been hindering the sampling of kinetic events and therefore the high-throughput accumulation of simulations datasets containing the transition states of these molecular events.

Thanks to the recent maturation of Travelling-salesman based Automated Path Searching (TAPS) algorithm suite, this problem has been largely alleviated, at least for molecular interaction processes not driven by entropy (without structural components of super-flexibility). This methodological progress unprecedentedly enables the accumulation of atom-level mechanistic data for complex kinetic events of biomolecular interactions. To its least capability, such technology will offer in-depth kinetic insights into drug-target interactions for target families of particular therapeutic interest, e.g. agonist-GPCR interactions illustrated in the current study, and therefore enable rational design (lead optimization) of agonists or other drug modality where kinetics is a must-know component.

However, the practice of early stage drug discovery requires super high-throughput and medium accurate virtual screening of drug candidates of arbitrary modality. In such screening situations, the time-cost of physics-based simulations is obviously prohibitive, even with the acceleration by the TAPS suite. Acceleration through AI models trained on accumulated kinetic data is therefore inevitable. The present study proved that transition state structures of arbitrary candidate ligands to a particular target can be generated with acceptable accuracy by diffusion models, at least when the kinetic data for the interaction process between this target and tens of diverse ligands has been accumulated for training the model. These results indicate a new paradigm for the prediction of transition state structures and kinetic rates of complex biomolecular interactions.

# Conclusion

GPCRproc combines pretrained diffusion models with TS supervision from 22 S1PR1 ligand systems to generate and rank ligand-dependent candidate complexes. Its ligand-conditioned backbone selector, pocket-conditioned reconstruction and all-atom ranker connect simulation-derived mechanistic data with structural prediction. Evaluation across held-out ligand systems supports this approach while showing that ranking accuracy depends on the structural metric and selection depth. We propose this combination of automated path searching and AI-based structural modeling as a new paradigm for investigating complex biomolecular interactions: transition-state data guide structure prediction, and the resulting candidates can provide starting points for future free-energy and dynamical calculations aimed at predicting kinetic rates.

# Author contributions

Hao Wu, Jianyu Yang, Lizhe Zhu and Yuzhe Zhou designed the framework. Yuzhe Zhou implemented the model code and performed the computational runs. Yuzhe Zhou and Jianyu Yang analyzed and processed the data. Jianyu Yang, Rujuan Ti, Yuzhe Zhou and Kun Xi preprocessed the data. Jianyu Yang, Yuzhe Zhou and Lizhe Zhu wrote the manuscript. All authors contributed to discussions of the research questions and refinement of the study.

# GPCRproc Supplementary Information

Jianyu Yang[1,†], Yuzhe Zhou[1,3,†], Rujuan Ti[3], Kun Xi[3], Chuhao Wu[3], Zhen Li[4], Hao Wu[2,*], Lizhe Zhu[1,3,*]

[1] Warshel Institute for Computational Biology, Department of Bioinformatics, School of Medicine, The Chinese University of Hong Kong, Shenzhen 518172, China.

[2] School of Mathematical Sciences, Institute of Natural Sciences and MOE-LSC, Shanghai Jiao Tong University, Shanghai 200240, China.

[3] Ridging Biotechnology Co. Ltd., Unit B, 9th Floor, Building 1, Weiguang Life Science Park Phase II, Beizhen Road 669, Guangming District, Shenzhen, China.

[4] School of Science and Engineering, The Chinese University of Hong Kong, Shenzhen 518172, China.

† These authors contributed equally.

* Corresponding authors: Hao Wu (hwu81@sjtu.edu.cn); Lizhe Zhu (zhulizhe@cuhk.edu.cn).

## Supplementary Methods

### S1. Backbone-selector implementation

The BioEmu backbone ensemble was divided into 2,433 selector-fitting structures and a disjoint pool of 2,432 structures used for ranking. The first structure in the fixed selector-fitting partition served as the coordinate-alignment reference for feature extraction. Each backbone was represented by 200 transmembrane C$\alpha$ coordinates. Alignment used the 83 C$\alpha$ atoms in TM2–TM4, whereas the selector target was calculated from the 117 C$\alpha$ atoms in TM1, TM5, TM6 and TM7. Principal-component analysis retained 64 components; 77 helix-geometry features were appended to give 141 backbone features. Coordinate standardization, principal-component analysis and geometry-feature standardization were fitted on the selector-fitting partition and applied unchanged to the ranking pool.

The backbone selector was ligand-conditioned and used ligand information together with transmembrane-helix geometry to rank the 2,432 test backbones separately for each ligand. The five highest-ranked backbones per ligand were used for reconstruction.

### S2. Structural comparison and atom correspondence

Full-complex labels were calculated after receptor alignment on the TM2–TM4 C$\alpha$ set. The resulting rigid transformation was applied once to all protein and ligand atoms; the ligand was not independently refitted. Protein backbone atoms comprised N, C$\alpha$, C, O and OXT, and all remaining protein heavy atoms were assigned to the side-chain subset. Ligand labels used matched ligand heavy atoms. For evaluation, complex RMSD was calculated over the 2,423 matched protein heavy atoms and all ligand heavy atoms.

Ligand atom correspondence was obtained from a connectivity graph whose node labels comprised atomic number, force-field atom type and partial charge rounded to four decimal places. Edges represented connectivity; bond order, aromaticity and stereochemistry were not used in the graph match. The identity mapping was evaluated separately, and enumeration stopped after 4,095 non-identity isomorphisms. Symmetry-related protein atom swaps were allowed for ASP (OD1/OD2), GLU (OE1/OE2), ARG (NH1/NH2), LEU (CD1/CD2), VAL (CG1/CG2), PHE (CD1/CD2 and CE1/CE2) and TYR (CD1/CD2 and CE1/CE2). For each subset, the reported deviation was the minimum root-mean-square deviation over its permitted correspondences.

For an atom subset $\mathcal{S}$ with $N_{\mathcal{S}}$ matched atoms, the structural error was

$$d_{\mathcal{S}}(C,G_s)=\min_{\pi\in\Pi_{\mathcal{S}}}\left[\frac{1}{N_{\mathcal{S}}}\sum_{a\in\mathcal{S}}\left\|\boldsymbol{R}^{*}\boldsymbol{x}_a+\boldsymbol{t}^{*}-\boldsymbol{y}_{\pi(a)}\right\|_2^2\right]^{1/2}, \tag{8}$$

where $(\boldsymbol{R}^*, \boldsymbol{t}^*)$ is the receptor-derived rigid transformation and $\Pi_{\mathcal{S}}$ is the set of permitted atom correspondences. The full-complex target combined the matched protein and ligand heavy-atom errors according to

$$d_{\mathrm{complex}} = \left[ \frac{N_{\mathrm{P}} d_{\mathrm{P}}^2 + N_{\mathrm{L}} d_{\mathrm{L}}^2}{N_{\mathrm{P}} + N_{\mathrm{L}}} \right]^{1/2} . \tag{9}$$

## S3. Reference-defined known-pocket reconstruction

For each modeled system, the reference receptor was aligned to the reconstructed receptor on TM2–TM4. The transformed reference-ligand centroid defined the docking-pocket centre. The flexible side-chain mask contained every residue with a side-chain heavy atom within 5 Å of the reference ligand, together with the fixed panel in Supplementary Table S1. The same fixed 15-residue set was used to construct residue-specific ligand contact features for quality estimation (Section S4). Fixed-panel side-chain RMSD was reported as a separate evaluation quantity.

***Table S1. Fixed receptor residues included in the flexible side-chain mask. Residue indices follow the receptor structures used in this study.***

| | | | | |
| --- | --- | --- | --- | --- |
| Y29 | K46 | D91 | Y98 | F125 |
| S131 | F210 | Y221 | F265 | W269 |
| L276 | E294 | L297 | N307 | Y311 |

PULCHRA reconstructed the full backbone, H-Packer supplied the initial side chains and DiffDock-Pocket sampled ligand translation, rotation and internal torsions together with the permitted side-chain torsions. For each ligand, 50 candidate complexes were generated from each of the five selected backbones, giving 250 candidates per complete ligand-specific pool. Complete pools were available for all 22 systems in 22-LOLO and ten systems in New11. The New11 system z33 was excluded from the all-atom evaluation because two of its backbone docking runs were incomplete. Reference ligand coordinates were not supplied as an initial ligand pose; the reference complex provided the pocket centre and flexible-residue mask.

## S4. Full-complex quality-estimator architecture

Protein and ligand elements were embedded separately in 24 dimensions, and the three atom roles (protein backbone, protein side chain and ligand) were embedded in 8 dimensions. The model did not encode amino-acid identity, ligand bond order or aromaticity. All radial-basis expansions used 16 Gaussian functions with centres uniformly spaced between 0 and 16 Å and width $16/15$Å.

For each ligand atom, the contact branch retained at most the 16 nearest receptor atoms within 8 Å. Each contact combined the ligand and receptor element embeddings, their role embeddings and the radial-basis distance features. A two-layer multilayer perceptron (MLP) with 64 hidden units and SiLU activations encoded the contacts; masked mean and maximum pooling formed the complex-level contact representation. The ligand-connectivity branch combined the two endpoint element embeddings with a radial-basis expansion of bond length, applied a two-layer 64-unit SiLU MLP and averaged over bonds.

In the residue branch, protein element and role embeddings were averaged within each residue. Residue centres were calculated from their constituent atoms, and radial features described the mean atom-to-residue-centre distance and the distances from each residue centre to the protein and ligand centres. A two-layer 64-unit SiLU MLP encoded each residue. Mean and uncentred second-moment pooling summarized the residue representations. Mean and uncentred second-moment pooling of ligand element embeddings provided the ligand-composition summary.

The pooled contact, bond, residue and ligand summaries were concatenated and projected through a shared MLP to a 64-dimensional representation. Four separate linear regression heads with softplus activations predicted full-complex, backbone, side-chain and ligand errors.

Residue-specific ligand contact features from the fixed 15-residue pocket (Supplementary Table S1) were combined with the shared representation. The ranking score incorporated the predicted complex error, a ligand-error prediction and a learned pose correction. This score was used to rank generated candidates; the estimator did not modify candidate coordinates.

## S5. Quality-estimator training and evaluation

The quality-estimator dataset contained 7,843 all-atom structures from the 22 fitting systems: 7,623 structures from node and enhanced-sampling trajectories and 220 structures from enhanced TS reference ensembles. Parent groups were kept intact when assigning 7,087 structures to training and 756 to validation. The validation set contained the same ligand systems as training and was used as a within-system diagnostic. Target means and standard deviations were computed from the training partition only.

The shared network was initialized from the preceding full-complex regressor, and each auxiliary output layer was initialized by copying the full-complex output weights. Optimization used AdamW with a learning rate of $10^{-5}$ for the transferred protein and ligand element embeddings, $3 \times 10^{-4}$ for the remaining parameters and weight decay $10^{-4}$. The effective batch size was 32, the gradient norm was clipped at 5 and training used mixed precision. The four standardized Smooth L1 regression losses had equal weights. The model used for external evaluation was trained for 20 epochs with random seed 52; validation did not select the final checkpoint.

For target $t$, predictions and labels were standardized with the corresponding training-partition mean and standard deviation. The equally weighted four-head regression component of the training objective was

$$\mathcal{L} = \sum_{t \in \{\text{complex,backbone,sidechain,ligand}\}} \frac{1}{|\mathcal{D}_t|} \sum_{i \in \mathcal{D}_t} \text{SmoothL1}\,(\hat{d}_{it}, d_{it}), \tag{10}$$

where $\mathcal{D}_t$ contains samples with a valid label for target $t$ and the arguments of the Smooth L1 penalty denote the standardized values. Equation (10) describes the four-head regression component. Training also included pose-related regression and orientation-ranking losses.

The external set comprised two primary systems (new3_rdg001 and ponesimod) and nine auxiliary systems (nibr0213, ossl, spm354, stk, vpc03090p, vpc23019, vpc44116, w146 and z33). None of these 11 systems or their generated candidates contributed to selector or quality-estimator fitting, feature or target normalization, or checkpoint selection.

In the 22-system LOLO evaluation, each ligand system was held out once for testing while the remaining 21 systems were used for training. Evaluation metrics were summarized by an unweighted macro-average across the 22 folds, with equal weight given to each ligand system.

# Supplementary Results

## Comparison of candidate selection and interface accuracy

The supplementary all-atom analysis included 22 ligand systems in 22-LOLO and ten systems with complete candidate pools in New11. Each pool contained 250 DDP-generated complexes. Classifier 2 and DDP confidence ranked identical candidate coordinates. Top-1 denotes the first-ranked candidate. Best@5 denotes the candidate with the lowest reference complex RMSD among each ranker’s first five candidates, and the complex Oracle denotes the candidate with the lowest complex RMSD in the full pool. Ligand and side-chain RMSDs were measured on these same selected structures.

For ponesimod, classifier 2 selected the same complex at Top-1 and Best@5, with a ligand RMSD of 2.667 Å and a 4 Å pocket side-chain RMSD of 2.153 Å. For DDP, the ligand RMSD decreased from 4.216 Å at Top-1 to 2.662 Å at Best@5, while the corresponding pocket RMSDs were 2.158 and 2.133 Å. For new3_rdg001, the classifier 2 Best@5 candidate had a lower ligand RMSD than its Top-1 candidate (2.378 versus 12.300 Å), but a higher pocket RMSD (2.923 versus 2.656 Å). The corresponding DDP ligand RMSDs were 2.849 and 2.604 Å, and its pocket RMSDs were 2.813 and 2.721 Å (Fig. S1).

We also calculated the complex RMSD difference between each selected candidate and the Oracle from the same ligand-specific pool. In 22-LOLO, DDP had smaller mean gaps than classifier 2 at both Top-1 (0.147 versus 0.208 Å) and Best@5 (0.041 versus 0.110 Å). In New11, the mean Top-1 gaps were similar, at 0.194 Å for DDP and 0.204 Å for classifier 2. At Best@5, classifier 2 had a smaller mean gap than DDP (0.048 versus 0.142 Å; Fig. S2). Differences were calculated within each system before averaging, with equal weight given to each ligand system.

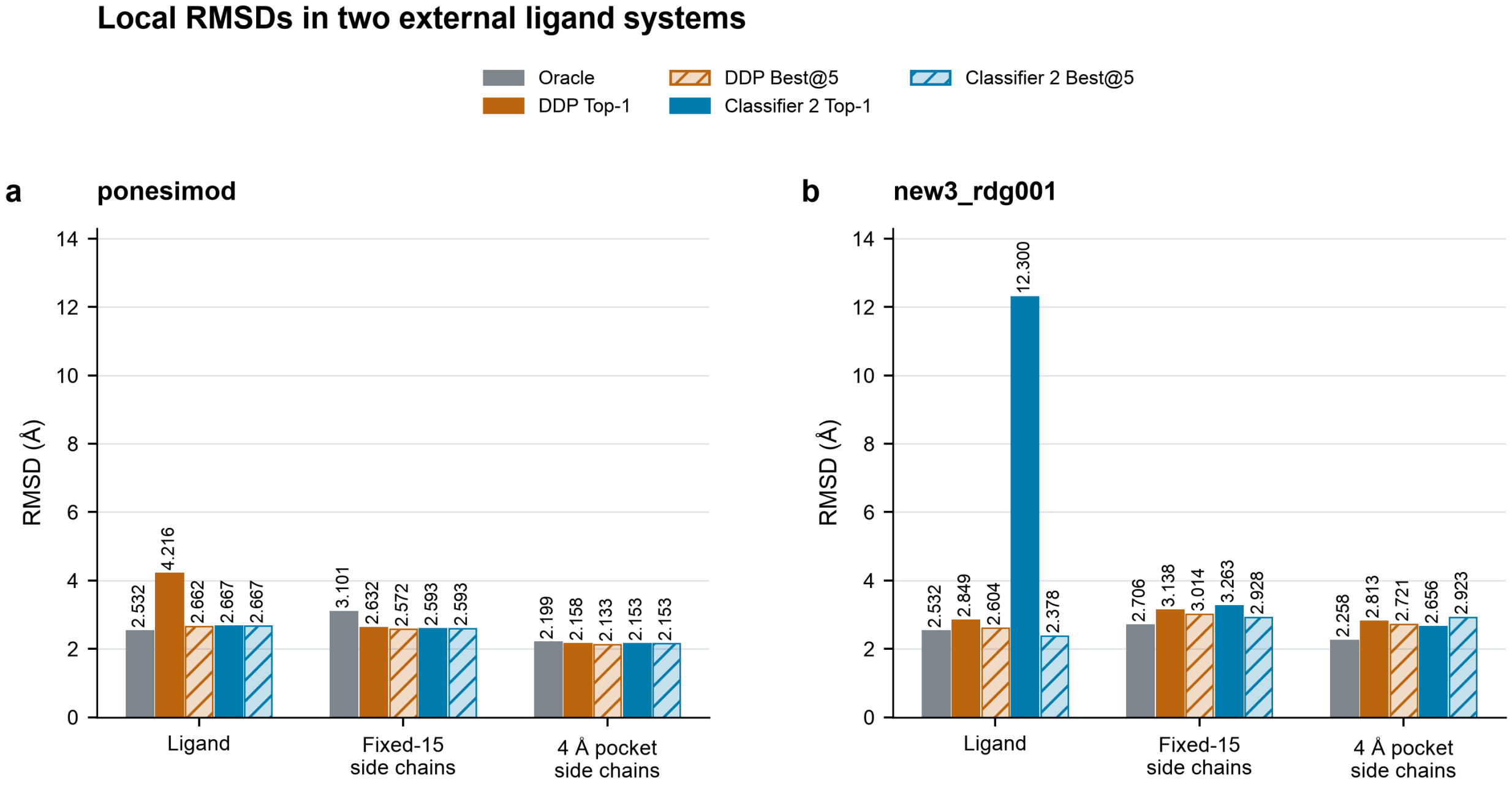

**Figure S1 | Local accuracy of selected complexes for two positive ligand systems in New11.**
**a,b, Ligand, Fixed-15 side-chain and 4 Å pocket side-chain RMSDs for ponesimod (a) and new3_rdg001 (b). Grey bars indicate the complex Oracle. Orange and blue bars indicate DDP and classifier 2 selections, respectively, with solid bars showing Top-1 and hatched bars showing Best@5. Top-1 is the first-ranked candidate. Best@5 is the candidate with the lowest reference complex RMSD among each ranker’s first five candidates, and the complex Oracle is the candidate with the lowest complex RMSD among all 250 candidates. Each bar reports a local RMSD of that selected complex; local errors are not independently minimized for each metric. Fixed-15 RMSD uses matched side-chain heavy atoms in the prespecified set of 15 residues. The 4 Å pocket comprises residues with a side-chain heavy atom within 4 Å of a ligand heavy atom in the TS reference, and its RMSD uses matched side-chain heavy atoms. All RMSDs are relative to the prespecified TS reference after receptor alignment on the 83 Cα atoms of TM2–TM4, without an additional ligand fit. Numerical labels report RMSDs in Å.**

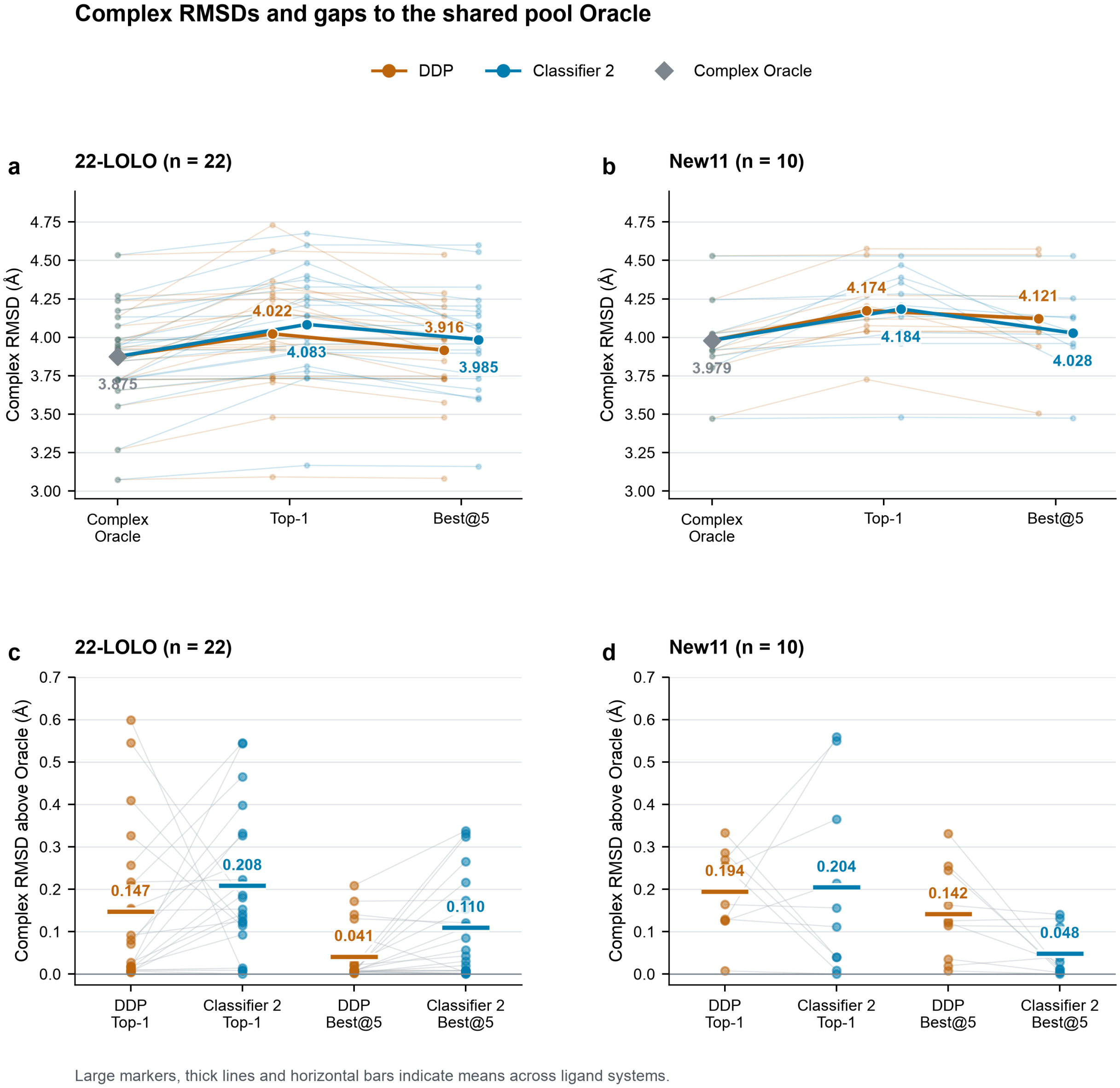

**Figure S2 | Per-system complex RMSDs and gaps to the shared pool Oracle.**
**a,b, Complex heavy-atom RMSDs of the Oracle, Top-1 and Best@5 selections in 22-LOLO (22 systems, a) and New11 (ten systems, b). Orange and blue indicate DDP and classifier 2, respectively. Thin lines connect results for individual ligand systems. Thick lines and large circles indicate means across systems, and the grey diamond marks the mean complex Oracle RMSD. c,d, Differences between each selected candidate’s complex RMSD and the Oracle RMSD from the same pool in 22-LOLO (c) and New11 (d). Each point represents one ligand system. Thin grey lines pair DDP and classifier 2 results for the same system at the same rank cutoff. Horizontal bars indicate means. Top-1, Best@5 and Oracle follow the definitions in Figure S1. Both rankers use the same 250 candidate coordinates per system. Differences are calculated within systems before averaging, and all means give equal weight to each ligand system. Numerical labels report means in Å.**